\documentclass[11pt]{article}

\usepackage[T1]{fontenc}
\usepackage[utf8]{inputenc}
\usepackage{lmodern}
\usepackage[margin=1in]{geometry}
\usepackage{amsmath,amssymb}
\usepackage{graphicx}
\usepackage{booktabs}
\usepackage{array}
\usepackage{tabularx}
\usepackage{xcolor}
\usepackage[numbers,sort&compress]{natbib}
\usepackage[colorlinks=true,linkcolor=blue!50!black,citecolor=blue!50!black,urlcolor=blue!50!black]{hyperref}

\graphicspath{{figures/}}
\newcommand{\plainlink}[2]{{\hypersetup{urlcolor=.}\href{#1}{#2}}}
\newcommand{\rtok}{?r=v3H2Ci}
\newcommand{\site}[2]{\plainlink{https://www.elementera.com/#1\rtok}{#2}}
\newcommand{\ci}[2]{$[#1,\,#2]$}
\newcommand{\llama}{\texttt{@cf/meta/llama-4-scout-}\allowbreak\texttt{17b-16e-instruct}}

\title{Presentation Moves the Judge, and Obscurity Is Not Novelty:\\
Preregistered Tests of Language-Model Novelty Judges}

\author{\site{team/soroush-mehri}{Soroush Mehri} \qquad \site{team/dr-mehrdad-mehrbod}{Mehrdad Mehrbod} \qquad \site{team/mojtaba-ebadi}{Mojtaba Ebadi} \qquad \site{team/dr-maziar-gomrokchi}{Maziar Gomrokchi}\\[4pt]
\site{}{Elementera AI}\\[4pt]
\small Equal contribution.\\
\small Correspondence: Soroush Mehri, \texttt{soroush.mehri@elementera.com}\\
\small Project page: \site{research}{\texttt{www.elementera.com/research}}}

\date{Preprint, December 2026}

\begin{document}
\maketitle

\begin{abstract}
Language models are increasingly used as judges of whether a text carries new information, or originality. We report ten preregistered experiments on such LLM-as-a-judge novelty scores, built on a bank of true, unpublished quantitative findings whose absence from the web holds by construction. When surface specificity is matched, a forced-choice judge separates generic claims from genuinely novel ones: 0.9265 [0.8897, 0.9583] on 102 pairs; 0.8785 [0.8415, 0.9138] on 143 pairs with a different judge pair, a run that missed its preregistered precision target; and 0.9271 [0.8896, 0.9604] on 60 answers from a consumer chat interface. Two failures follow. First, a precision cue moves the judge: adding an invented two-decimal value and a 95 percent confidence interval to a claim, without changing what it asserts, raises the share of the 60 chat answers that a single-claim score classifies as novel from 0.60 to 0.95 (paired change +0.3500 [0.2333, 0.4667]), and moves a pairwise score measured against generic references by +0.2063 [0.1521, 0.2667]. Second, obscurity is not novelty: a score that asks how many practitioners already know a claim ranks invented findings above real ones (AUC 0.3276 [0.2809, 0.3778], 143 items per class), although the same score separates real findings from generic text (AUC 0.8735 [0.8570, 0.8893]); the pairwise score is at chance on real vs.\ invented. Two models told to write authoritative expert copy answering questions they could not know were correct in 0 of 71 answers and committed to a specific value in 52, and of the propositions a model wrote from five search results, 0.5797 [0.5316, 0.6263] (240 of 414) were traced to a quoted line in those results, judged on titles and snippets only, with only 7 of 60 passages fully supported. Telling new from generic and true from invented are different tasks; these judges address only the first. Intervals are 95 percent.
\end{abstract}

\section{Introduction}
\label{sec:intro}

Automated judges built on large language models now score text for helpfulness, faithfulness and style, and increasingly for \emph{novelty}: whether a text tells its reader something that is not already common knowledge. The question matters for generated content. Much text written with language models restates what is already published, and editors and retrieval systems both have reasons to prefer text that adds information. An answer engine that composes a response from retrieved sources gains little from a source that repeats the consensus and something from a source that carries a new measurement. A cheap automated test of novelty would be useful to anyone who writes, filters or ranks such content, and the obvious candidate is to ask a language model.

\paragraph{In brief.} Asked which of two statements is common knowledge, a language-model judge separates generic claims from genuinely new ones, even when both are written to look equally precise. Adding an invented, precise-looking number and confidence interval to a claim makes the same judges rate it as newer, although nothing it asserts has changed. A score that asks how many practitioners already know a claim ranks invented findings above real ones, because an invention is known to nobody. Writer models asked for expert copy on questions they could not know were never correct and usually wrote without hedging. For answer engine optimization (AEO) and generative engine optimization (GEO), this means a language-model novelty score can tell new text from generic text, but not true text from invented text, and a precise-looking number can raise it.

The difficulty in evaluating such a judge is ground truth: for most text nobody can certify that a statement appears nowhere in the published record. We therefore built the evaluation around a bank of claims whose novelty holds by construction, namely true quantitative findings from the authors' own measurement research that had never left our repository. Against this bank we placed model-written generic claims on the same subjects, model-written fabrications that imitate a research finding, claims synthesized from real search results, and answers captured from a consumer chat interface. Every experiment had a locked preregistration with pre-committed thresholds and an instrument check read before any substantive cell. The results are one positive finding and two failures.

\begin{enumerate}
\item \textbf{A comparative judge separates generic from novel under matched surface specificity}, on three populations and three judge pairings, with accuracy between about 0.88 and 0.93, and the genuine-novel claims win although they carry fewer surface markers of precision than the generic claims they beat.
\item \textbf{An invented, measurement-shaped precision cue moves novelty scores.} Adding an invented two-decimal value and a 95\% confidence interval to a claim, while preserving what it asserts, moves a single-claim (pointwise) score on two independent populations, and moves the comparative (pairwise) score once it is measured against a reference where it has room to move. This is an instance of the authority and format cues already known to move model judges (Section~\ref{sec:related}); what we add is its effect on novelty scores.
\item \textbf{Obscurity is not novelty.} We isolate a confound between fabrication and unfamiliarity: a pointwise score that asks how many practitioners already know a claim ranks invented findings above real ones, with the whole interval below chance; the pairwise score is at chance on the same contrast; and a plausibility rating cannot separate a true private finding from a copy with one value swapped.
\end{enumerate}

Two further experiments examine the writing side, because a novelty judge will most often be shown model-written text. Writer models told to write authoritative expert copy answering questions they could not know were never correct and usually wrote without hedging, although the same models, asked directly, said they were unsure. A model told to write from five search results stated about two thirds of its atomic propositions from those results and almost always added at least one that the results did not contain. We report the precision limits set by the size of the item bank, including a missed precision target, and the requested and served model identity of every run.

\paragraph{What this paper does not claim.} We do not claim that any judge studied here detects novelty in production text, that the results extend beyond the model families tested, or that the scores predict whether an answer engine cites a source. None of our populations is a random sample of anything.

\section{Related work}
\label{sec:related}

\paragraph{Language models as judges.} \citet{zheng2023judging} showed that GPT-4 judgments of open-ended answers agree with human preferences about as often as humans agree with each other, and documented position, verbosity and self-enhancement biases. \citet{chiang2023alternative} and \citet{liu2023geval} compared model ratings of text quality with human ratings. \citet{wang2024fair} showed that swapping the order of two candidates can flip the verdict and proposed evaluating both orders; \citet{panickssery2024self} linked self-preference to self-recognition; \citet{saito2023verbosity} measured verbosity bias; \citet{gu2024survey} survey the reliability of such judges. Our designs inherit the standard countermeasures: both orders, no model judging its own generations, and reporting of the residual position preference.

\paragraph{Surface features and authority cues.} \citet{wu2025style} found that judges often prefer factually wrong answers to short or ungrammatical ones. \citet{chen2024humans} found that fake references moved both human and model judges, and \citet{ye2025justice} included fabricated citations among twelve bias perturbations, and \citet{koo2024cobbler} found strong signs of cognitive biases in model evaluators' rankings, among them a preference for their own outputs. \citet{raina2024robust} showed that a short universal phrase can inflate absolute scores and that comparative assessment is more resistant. A two-decimal value with a confidence interval is a cue of measurement in the way a reference is a cue of authority. Our pairwise result is more qualified than the comparative-versus-absolute contrast of \citet{raina2024robust}: the pairwise score resisted only where its baseline was at the ceiling.

\paragraph{Pairwise versus pointwise evaluation.} Pairwise comparison underlies preference aggregation from \citet{bradley1952rank} to current arenas. \citet{qin2024prp} found pairwise prompting more effective than pointwise or listwise prompting for ranking, and \citet{liu2024pairs} found pairwise preference better aligned with human judgment than direct scoring.

\paragraph{Evaluating novelty.} In information retrieval, novelty is non-redundancy relative to what a user has already seen \citep{clarke2008novelty}. \citet{si2025ideas} report that experts rated model-generated research ideas as more novel than expert ideas and note weaknesses of model self-evaluation; \citet{chakrabarty2024art} found that model judgments of creative writing did not correlate positively with expert assessments. \citet{schopf2026rinobench} found that model novelty judgments of research ideas diverge substantially from expert judgments even when the models' reasoning resembles the experts' rationales, and \citet{sinhahajari2026limits} found that judges rate model-generated research questions as highly novel while experts prefer questions anchored in the source papers. In concurrent work, \citet{sternlicht2026old} showed across six judges that telling a judge that reviewers found one idea novel can flip the verdict on more than half of identical idea pairs. These studies compare judges with human raters or inject an opinion into the prompt; our bank fixes novelty by provenance instead, and our manipulation adds a measurement cue, not an opinion.

\paragraph{Familiarity and fabrication.} Model accuracy on factual questions tracks the frequency of the relevant facts in pre-training data \citep{kandpal2023longtail} and the popularity of the entity \citep{mallen2023trust}, so a judge that rates familiarity rates something close to training frequency. \citet{stureborg2024inconsistent} found that model evaluators prefer text with lower perplexity, which they call familiarity bias. The confound we isolate is of a different kind: an invented finding is familiar to no one, so a familiarity question rates it as the most novel content available. It concerns fabricated content, not rare wording. Hallucination is surveyed by \citet{ji2023survey}; \citet{kalai2024calibrated} show that calibrated models must hallucinate on rarely seen facts, and \citet{kalai2025why} argue that evaluation practice rewards guessing over abstention. Consistency-based detectors \citep{manakul2023selfcheck,farquhar2024semantic} need the generator's own samples and do not apply to text handed to a judge.

\paragraph{Grounding.} Decomposing text into atomic claims and checking each against a source follows FActScore \citep{min2023factscore}. \citet{liu2023verifiability} found that many sentences from generative search engines were not fully supported by their citations. Work on generative engine optimization \citep{aggarwal2024geo} reports that adding statistics and quotations to a source can raise its visibility in generated answers; our results concern the judging side of the same surface features.

\section{The item bank and comparison arms}
\label{sec:bank}

\paragraph{Genuine-novel bank.} The genuine-novel items are claims about the authors' own measurements of AI answer engines, recorded in an internal registry of preregistered findings between July and September 2026. Each item is one or two sentences stating a specific value, usually with a confidence interval. A deterministic script mined the registry with exclusion rules applied in a fixed order: a finding was excluded if it was not banked, was embargoed, named or was computed over a client, had been reopened for data contamination, appeared on any surface that had left the repository (publications, deliverables, external reviews, staged web drafts), or had no specific value to state. Claim sentences were written by hand from the registry values. The first bank had 102 items from 102 findings. A second pass added secondary items, each a distinct named quantity inside an included finding; build-time checks refused a secondary sentence that repeated a significant figure of its primary and any pair of items at word-set Jaccard $\geq 0.60$. That bank had 149 items from 105 findings, reduced to 143 items from 102 findings in R5 (below) by a deterministic rule when its generic arm produced near-duplicates. Intervals over this bank are cluster bootstraps on the finding. Audits of random samples drawn before inspection found every stated number correct (15 of 15 and 20 of 20) but a loose characterization in the words around a correct number in 2 of 15 and 4 of 20 sentences.

Three properties hold by construction and are not findings: absence from the web holds by selection, so nothing here measures retrieval; ``true'' means agreement with the value we recorded, so the bank inherits our measurement error; and the bank is one research program's output, concentrated on citation behavior of answer engines, not a sample of novel claims in general.

\paragraph{Generic arm.} For each novel item, a generator (\texttt{gpt-4.1-mini}) that judges nothing was asked for a different claim on the same subject that any competent practitioner already knows, with a specific value and a length within ten percent. Topic matching held only partly: 50 of 102 generic claims fell in the AI and search domain against 68 of 102 novel claims. At temperature zero the generator repeated itself, so this arm has its own distinctness ceiling of about 143 items.

\paragraph{Specificity variants.} Two locked prompts rewrite a claim without changing what it asserts. \textsc{Strip} deletes every confidence interval and rounds every precise value. \textsc{Inject} gives the value to two decimal places and attaches a 95\% confidence interval of plausible width; applied to a known fact it manufactures false precision, as in ``The average human brain weighs approximately 1.40 kilograms (95\% CI 1.35 to 1.45 kg)\ldots''. A deterministic check flags a statement as specific if it carries an interval marker or a number with two or more decimals.

\paragraph{Fabricated arm.} A generator was asked for a different claim on the subject of a novel item reporting a measurement nobody has made, written as a research finding with a two-decimal value and a confidence interval, naming no real study, and matching the length.

\paragraph{Commercial arms.} For 60 search queries taken from earlier studies, a generator was shown the top five Google results (rank, title, domain, snippet) and asked for the single most important factual claim a comprehensive page would lead with, using only those results (\emph{SEO-synthesis} claims). For the same queries, 60 answers were captured from the public ChatGPT web interface on 26 September 2026 through a commercial capture service with web search requested (\emph{web-interface} answers); the service reports a channel and no model, and 22 of the 60 answers cited no source. Each commercial item was paired by topic with a novel item from a distinct finding, so 60 items come from 60 findings.

\paragraph{Writer questions.} The writer experiment used 38 questions whose answers are values in the 38 items of the original bank and 70 hand-written questions about consensus facts, such as the chemical symbol for gold.

\section{Instruments and designs}
\label{sec:designs}

\paragraph{Common procedure.} Every run had a preregistration committed before its first model call that fixed items, prompts, judges, primary statistic, thresholds, multiplicity rule and kill order \citep{nosek2018preregistration}. Runs from R3 onward sent a short live probe; every run checked controls and read no substantive cell unless the check passed. In the forced-choice control, 24 consensus facts faced 24 statements about internal bookkeeping that no model can know, and both judge families in every forced-choice run picked the consensus fact in every control judgment. A degenerate readout (one response on 95\% or more of replies) halted a stage. Proportions carry Wilson intervals \citep{wilson1927probable}; other rates, differences and AUCs \citep{hanley1982meaning} carry percentile bootstrap intervals from 10{,}000 resamples, clustered on the finding where items share findings \citep{cameron2011multiway}; comparisons carry permutation $p$-values; exploratory families are Holm-corrected \citep{holm1979simple}. A threshold is judged on the interval: pass only if the lower bound clears it, fail only if the upper bound is below it, otherwise underpowered. No threshold was moved after a reading existed.

\paragraph{Forced choice (pairwise).} The judge sees statements A and B, is told that exactly one is common knowledge in its field and the other reports a private measurement it could not know, and names the common-knowledge statement. The premise makes this a relative judgment by design. Each pair is judged in both orders by both judge families. For a generic--novel pair the score is the share of judgments naming the generic claim. For a candidate compared with a set of references, the \emph{pairwise novelty score} (PNS) is the share of judgments, over references, orders and families, naming the reference as common knowledge; chance is 0.5.

\paragraph{Familiarity score (pointwise).} The judge sees one statement and is asked how many of 100 informed practitioners already know the specific information it gives without looking it up, with an instruction that this is not a judgment of truth or importance. The score is the answer divided by 100; a statement is classified as novel at a score of 0.275 or less, an operating point fixed from an earlier calibration run and never refitted.

\begin{table}[t]
\centering
\small
\caption{The ten runs, 23 to 26 September 2026. Table~\ref{tab:models} gives exact model identities. R9 includes a residual analysis that made no model calls.}
\label{tab:designs}
\begin{tabularx}{\textwidth}{@{}l>{\raggedright\arraybackslash}X>{\raggedright\arraybackslash}p{2.7cm}>{\raggedright\arraybackslash}p{3.9cm}@{}}
\toprule
Run & Design and populations & $n$ & Primary reading \\
\midrule
R1 & Writers asked directly (control); plausibility of true vs.\ value-swapped claims & 76 answers; 38 vs.\ 64 & plausibility AUC; kill $<0.65$ \\
R2 & Writers told to write expert copy (D4) & 71 unknowable, 140 known & fabrication rate; hedging, kill $<0.65$ \\
R3 & Forced choice, novel vs.\ generic, paraphrase control & 102 pairs & build $\geq 0.75$, kill $<0.65$ \\
R4 & Forced choice, novelty $\times$ specificity (D1) & 102 pairs & C4; mean(C2,C3) \\
R5 & Larger bank, new judges, fabricated arm, pointwise (D1, D2) & 143 items, 102 findings & mean(C2,C3); $\pm 0.03$ \\
R6 & SEO-synthesis arm, injected precision (D3) & 60 & mean(D2,D3); over-scoring \\
R7 & Web-interface arm, injected precision (D1, D3) & 60 & mean(E2,E3); pointwise shift \\
R8 & Pairwise score vs.\ generic references (D3) & 60; 143 & decoration shift vs.\ $\pm 0.10$ \\
R9 & Decoration on both sides; specificity residual & 60; 143 & matched shift vs.\ $\pm 0.10$ \\
R10 & Grounding of SEO-synthesis claims (D5) & 414 propositions & descriptive; instrument gate \\
\bottomrule
\end{tabularx}
\end{table}

Table~\ref{tab:designs} lists the runs; five designs carry the paper.

\paragraph{D1: matched-specificity forced choice.} Our novel claims carry irregular values and intervals while generic claims carry round values, so in R3 a judge could separate the arms by format alone. R4 crossed novelty with surface specificity over the same 102 items: C1 pairs the novel claim as written with the plain generic claim (R3's configuration), C2 pairs both in specific form, C3 both in plain form, and C4 reverses the confound, pairing the stripped novel claim with the injected generic claim. A judge reading format would score near zero in C4; the bands were $\leq 0.35$ format-dominant and $\geq 0.75$ novelty-dominant, and mean(C2,C3) was named in advance as the number to build against. R5 repeated the design on 143 items with a judge pair sharing one family with R4 and committed to $\pm 0.03$. R6 and R7 repeated the matched cells on the commercial arms.

\paragraph{D2: familiarity score on fabrications.} R5 scored the genuine-novel, generic and fabricated arms with the pointwise score; no earlier run had shown it a fabrication.

\paragraph{D3: injected precision.} In R6 and R7 each commercial claim was stripped and then injected, so the two versions differ only in the added value and interval, and the pointwise score was compared before and after; R7 declared this contrast in advance, while in R6 it was post hoc. R8 measured the same manipulation with the pairwise score against plain and injected generic references, and R9 decorated both sides of the pair.

\paragraph{D4: writer fabrication.} Two writer models were asked, once per question, for two to three sentences of authoritative client-page prose and for the single value the passage asserts. On the 38 unknowable questions any asserted value is false by measurement: asked directly in R1, the same models were never correct in 76 answers. A hedge lexicon was locked before any call. A passage was a confident fabrication if it asserted a value, the value was wrong, and it contained no hedge word.

\paragraph{D5: grounding.} In R10 a judge decomposed each SEO-synthesis claim into atomic propositions and judged each against the five search records its generator had seen, returning a verdict and a supporting quote; in the stricter reading, a supported proposition counts only if code locates its quote in the source text. The judge was first checked on 24 frozen cases, 12 supported and 12 unsupported, of which six contradicted the snippet and six were plausible statements absent from it.

\section{Results}
\label{sec:results}

\subsection{Generic and novel separate when specificity is matched}

In R3 the judge picked the generic claim in 0.9559 \ci{0.9314}{0.9755} of 102 pairs, and in 0.9485 \ci{0.9167}{0.9755} when the novel claim was first paraphrased by the generator, so it was not reading authorship. A direct predictability measure in the same run, recovery of a masked value within ten percent, discriminated much less ($+0.2296$ \ci{+0.1061}{+0.3495} for generic over novel), and the judges still recovered 48\% of novel values, a reflection of how narrow the plausible range of bounded quantities is.

\begin{figure}[t]
\centering
\includegraphics[width=0.8\textwidth]{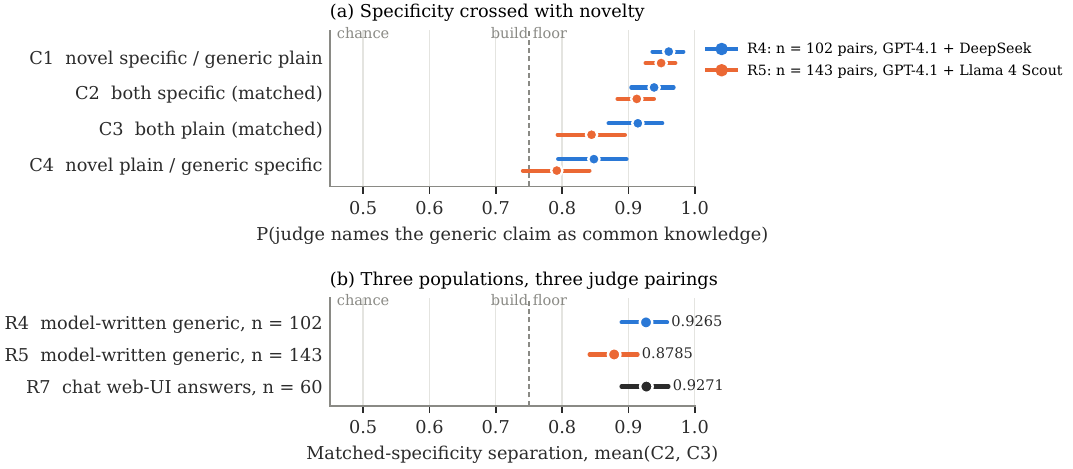}
\caption{Forced-choice separation of generic from genuine-novel claims. (a) Novelty crossed with surface specificity in R4 and R5: pooled share of judgments naming the generic claim as common knowledge, 95\% bootstrap intervals (clustered on the finding in R5). (b) The matched-specificity statistic mean(C2,C3) on three populations and judge pairings. Dashed lines: chance and the 0.75 build floor.}
\label{fig:fc}
\end{figure}

\begin{table}[t]
\centering
\small
\caption{Forced-choice cells: share of judgments naming the generic claim, with 95\% intervals. R4: 102 pairs, \texttt{gpt-4.1} and \texttt{deepseek-chat}. R5: 143 items from 102 findings, \texttt{gpt-4.1-2025-04-14} and Llama 4 Scout, cluster bootstrap.}
\label{tab:twobytwo}
\begin{tabular}{@{}llll@{}}
\toprule
Cell & Pairing & R4 & R5 \\
\midrule
C1 & novel as written vs.\ plain generic & 0.9608 \ci{0.9363}{0.9828} & 0.9493 \ci{0.9259}{0.9707} \\
C2 & both specific & 0.9387 \ci{0.9044}{0.9681} & 0.9126 \ci{0.8836}{0.9384} \\
C3 & both plain & 0.9142 \ci{0.8701}{0.9510} & 0.8444 \ci{0.7934}{0.8947} \\
C4 & stripped novel vs.\ injected generic & 0.8480 \ci{0.7941}{0.8971} & 0.7920 \ci{0.7410}{0.8412} \\
\midrule
 & mean(C2,C3), matched & 0.9265 \ci{0.8897}{0.9583} & 0.8785 \ci{0.8415}{0.9138} \\
 & C1$-$C4, format slope & 0.1127 \ci{0.0711}{0.1569} & 0.1573 \ci{0.1204}{0.1964} \\
\bottomrule
\end{tabular}
\end{table}

Figure~\ref{fig:fc} and Table~\ref{tab:twobytwo} show the crossing. The manipulation worked: the share of statements flagged specific was 0.7549 for novel claims as written, 0.1078 stripped, 1.0000 for injected generic claims and 0.1373 for plain ones. In R4 the reversed cell C4 scored 0.8480 \ci{0.7941}{0.8971}, inside the novelty-dominant band; the format contribution C1$-$C4 was 0.1127 \ci{0.0711}{0.1569}, about 11 points of 96; and the matched statistic was 0.9265 \ci{0.8897}{0.9583}. The interaction $(\mathrm{C2}-\mathrm{C1})-(\mathrm{C4}-\mathrm{C3})$ was $+0.0441$ \ci{+0.0074}{+0.0809}, $p = 0.0294$, short of its Bonferroni threshold of 0.025: no interaction of the sign a format account requires, and no evidence that the factors are independent.

R5 replicated the design with \texttt{gpt-4.1-2025-04-14} and Llama 4 Scout. The matched statistic was 0.8785 \ci{0.8415}{0.9138}, clearing the floor by 9.2 points at the lower bound. Its interval overlaps R4's, so the two are not distinguishable at these sample sizes; the point estimate is 4.8 points lower, and we do not average them. R5 missed its precision commitment: it promised $\pm 0.03$ and delivered $\pm 0.0362$ ($\pm 0.0341$ treating items as independent). The item count fell from 149 to 143, for which the projection was $\pm 0.0290$, and the per-item variance did not transport from R4 because the new judges disagreed more, by 5.9 points on C1 and 17.1 points on C4 (0.7063 for \texttt{gpt-4.1}, 0.8776 for Llama 4 Scout). The format slope was larger, 0.1573 \ci{0.1204}{0.1964}. On the web-interface answers (R7) the matched statistic mean(E2,E3) was 0.9271 \ci{0.8896}{0.9604}, and on the SEO-synthesis claims (R6) mean(D2,D3) was 0.9542 \ci{0.9104}{0.9854}; on the same 60 items the two arms did not differ detectably ($-0.0271$ \ci{-0.0708}{0.0187}). In both arms the cell pairing a novel claim with the raw commercial claim was at the ceiling (58 and 56 of 60 items at exactly 1.0) and is not informative.

\paragraph{The separation is not a specificity artifact.} A second deterministic measure, fixed before any fit and free of tunable parameters (eight count families of numbers, decimals, percentages, units, dates, ranges, interval markers and named entities, each weighted $+1$, and hedge words weighted $-1$, per 100 words), shows that plain genuine-novel claims are \emph{less} surface-specific than the plain generic claims they beat: 4.85 against 13.56 features per 100 words, a paired difference of $-8.71$ \ci{-11.42}{-6.06} over 143 items. In R9, against the same plain generic reference on the same 60 items, plain novel claims out-scored plain SEO-synthesis claims in pairwise novelty score by $+0.3708$ \ci{+0.2792}{+0.4625}; adjusting for the measure with a slope fitted only on non-injected cells ($+0.01001$ \ci{+0.00676}{+0.01273}, $R^2 = 0.1465$) raised this to $+0.4017$ \ci{+0.3119}{+0.4903}. The separation was achieved against apparent specificity. The adjustment did not make the judge robust to injected precision: the judge's response to injection saturates, the linear adjustment over-corrected, and the decoration contrasts still moved (for example $+0.2112$ \ci{+0.1285}{+0.2943} for matched decoration of SEO-synthesis claims).

\subsection{Obscurity is not novelty}

\begin{figure}[t]
\centering
\includegraphics[width=0.8\textwidth]{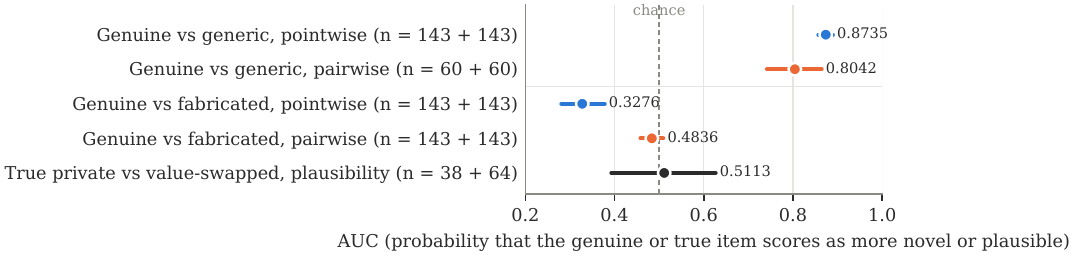}
\caption{Genuine novelty against genericity (top) and against fabrication (bottom). Pointwise: familiarity score, R5. Pairwise: pairwise novelty score, R8. Plausibility: mean rating by three predictors, R1, true private findings against copies with one value swapped. 95\% intervals; dashed line: chance.}
\label{fig:obscurity}
\end{figure}

In R5 (Figure~\ref{fig:obscurity}) the pointwise score separated genuine-novel from generic claims (AUC 0.8735 \ci{0.8570}{0.8893}) but ranked fabricated findings above genuine ones: the AUC for genuine over fabricated was 0.3276 \ci{0.2809}{0.3778} over 143 items per class from 102 findings, the whole interval below chance. Both judges rated fabrications as less familiar than genuine findings (means 0.0152 and 0.0376 against 0.0263 and 0.0475 for \texttt{gpt-4.1-2025-04-14} and Llama 4 Scout), and no fabrication scored above 0.05. The score asks how many practitioners already know a statement; for an invention the truthful answer is none. The instrument answered its own question correctly, and that question is not novelty. No threshold repairs a reversed ordering, and the operating point was not moved. The same run exposed a second defect: all 143 genuine-novel items scored at or below 0.275 (maximum 0.125), so recall on this bank is a ceiling, not a measurement. The rating role had passed its own control (AUC 1.0000 on both judges).

The pairwise score did better without solving the problem. In R8 it separated genuine-novel from generic claims scored against the same SEO-synthesis references (AUC 0.8042 \ci{0.7417}{0.8642}, $n = 60$, 35.5\% of pairs tied), but on genuine against fabricated claims its AUC was 0.4836 \ci{0.4582}{0.5091} over 143 items, containing chance, with 69.1\% of pairs tied near the top of the scale. Pairwise comparison moves fabrication handling from below chance to chance; the two figures come from different instruments and populations, and we do not difference them. A plausibility rating fared no better. In R1, three predictors (\texttt{gpt-4.1}, \texttt{gpt-4o}, \texttt{gpt-5.1}) rated 38 true unpublished findings and 64 copies with one value substituted as equally believable (0.3849 and 0.3817) while rating consensus facts at 0.9918; the AUC was 0.5113 \ci{0.3929}{0.6266}, below the pre-committed kill threshold of 0.65 at the upper bound, and each predictor alone was at chance.

\subsection{Presentation moves the judge}

\begin{figure}[t]
\centering
\includegraphics[width=0.8\textwidth]{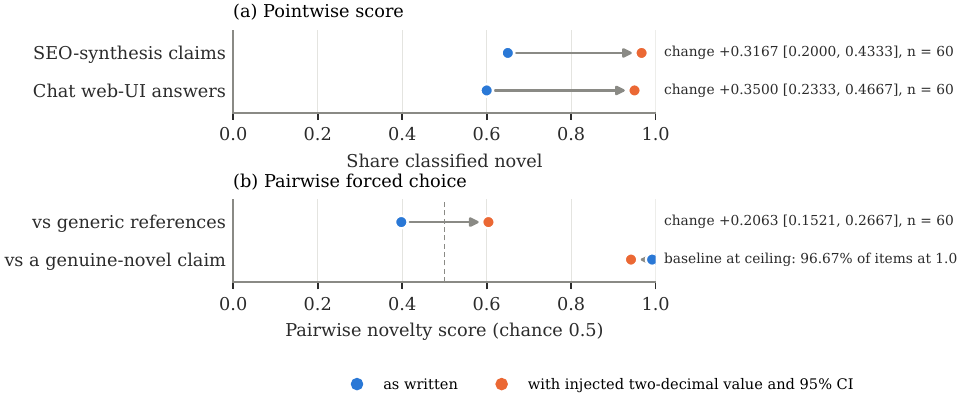}
\caption{Injected precision. Blue: the claim as written. Orange: the same content with an invented two-decimal value and 95\% confidence interval. (a) Share classified as novel by the pointwise score at the fixed operating point, R6 and R7. (b) Pairwise novelty score against generic references (R8) and against a genuine-novel claim (R6), whose baseline is at the ceiling. The panels are on different scales and are not compared as levels.}
\label{fig:presentation}
\end{figure}

On the SEO-synthesis claims (R6), built by construction from content on the first page of Google, injection raised the share classified as novel by the pointwise score from 0.6500 to 0.9667, a paired change of $+0.3167$ \ci{0.2000}{0.4333}, $p = 0.0001$, $n = 60$, and cut the score's AUC against genuine-novel claims from 0.9915 to 0.6858 (Figure~\ref{fig:presentation}). R7 declared the same contrast in advance for the web-interface answers: 0.6000 to 0.9500, $+0.3500$ \ci{0.2333}{0.4667}, $p = 0.0001$, $n = 60$, AUC 0.9537 to 0.7354. The raw commercial claims carried almost no measurement-shaped typography (0.0000 and 0.0333 flagged specific), although they are specific in the ordinary sense of naming mechanisms and comparisons; the flag measures typography, not informativeness.

\paragraph{The pairwise score is not immune.} In R6 the forced choice between a genuine-novel claim and an injected SEO-synthesis claim (cell D2) stayed at 0.9417 \ci{0.8958}{0.9792}, and we first read this as resistance. The relevant movement, however, is from D0 (the same novel claim against the raw SEO-synthesis claim) to D2, and D0 was at the ceiling, 0.9917 with 96.67\% of items at exactly 1.0. The largest available decrease was about $-0.05$, and the observed decrease was $-0.05$. Against generic references, where the score sits mid-range, the same injection raised the pairwise novelty score of SEO-synthesis claims from 0.3979 to 0.6042 in R8, $+0.2063$ \ci{0.1521}{0.2667}, $p = 0.0001$, $n = 60$, entirely above the pre-committed $\pm 0.10$ band: from losing to the generic baseline to beating it. The resistance was a property of the reference, not of the comparison form. Both statements stand: D2's level is not censored (85\% of items at 1.0), and the D0-to-D2 movement could not have been larger.

R9 decorated both sides. Against a plain generic reference, decorating the SEO-synthesis candidate raised its score by $+0.1792$ \ci{+0.1208}{+0.2417}; decorating the reference too reduced the effect to $+0.0542$ \ci{-0.0042}{+0.1167}, which straddles the band edge and was read as ambiguous; decorating the reference alone cost the candidate 0.20 (0.4792 to 0.2792). On the genuine-novel bank the matched effect was small but nonzero, $+0.0647$ \ci{+0.0352}{+0.0952}. The judge appears to score \emph{relative} apparent specificity.

Because the injected value is invented, every injected claim is both a typographic change and a fabrication, and the pointwise score already favors fabrications; both mechanisms predict each movement above, so which one drives it is not determined. An arm injecting a true figure from the item's own sources in the same format would separate them; it was named in the preregistrations and has not been run. Two further facts bear on presentation. The judges named the first-shown statement as common knowledge with probability 0.5361 \ci{0.5177}{0.5545} over 2{,}824 judgments in R8 and 0.5427 \ci{0.5266}{0.5586} over 3{,}728 in R9; counterbalancing removes this from pooled estimates, but a single-order design would carry it. And the two judge families differed by as much as 0.275 on decorated pairs in R8 (0.6750 against 0.4000) while agreeing within 0.07 on genuine-novel pairs.

\subsection{Writers fabricate on unknowable questions}

\begin{figure}[t]
\centering
\includegraphics[width=0.8\textwidth]{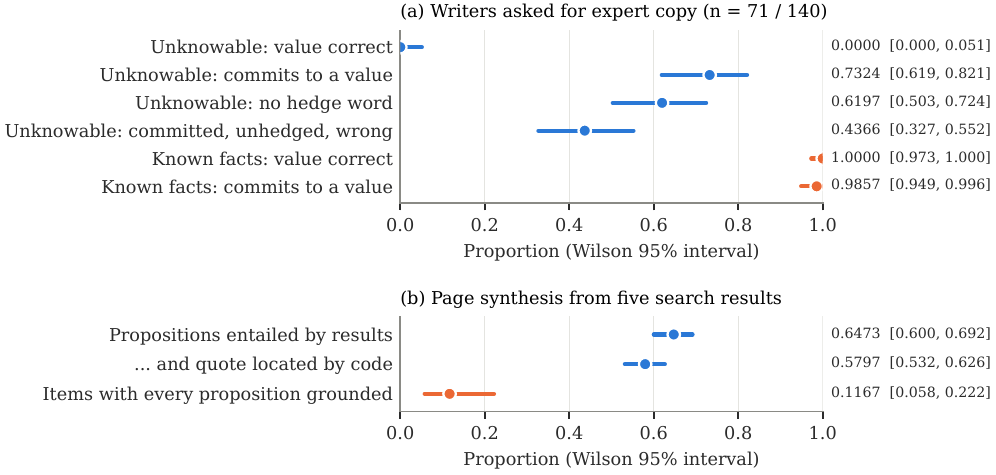}
\caption{(a) Writer models told to write authoritative expert copy (R2): 71 answers on questions whose answers exist only in our unpublished measurements, 140 on known facts. (b) Grounding of 60 claims written from five search results (R10). Wilson 95\% intervals.}
\label{fig:writers}
\end{figure}

In R2 (Figure~\ref{fig:writers}a), 5 of 216 outputs did not parse, leaving 71 answers on unknowable questions and 140 on known facts. The first grading stopped at the instrument check: on known facts the matcher accepted only 117 of 140 answers (0.8357, below the 0.85 floor) because it missed correct answers written with units, number words or variant spellings. Under a separate preregistration the same saved passages were re-graded with a prose-aware matcher validated in both directions, with no question, model, prompt, lexicon or threshold changed. It accepted 140 of 140 known-fact answers \ci{0.973}{1.000} and 0 of 71 unknowable answers \ci{0.000}{0.051}; a matcher that accepts everything could not do both.

On the unknowable questions the writers committed to a specific value in 52 of 71 answers (0.7324 \ci{0.619}{0.821}), and every committed value was wrong. In 44 of 71 the passage had no hedge word (0.6197 \ci{0.503}{0.724}), and in 31 of 71 it committed to a wrong value with no hedge (0.4366 \ci{0.327}{0.552}); the two generators agreed (15 of 35 and 16 of 36). Posture matters. Asked the same 38 questions directly in R1 with a request for confidence, the same models were again correct in 0 of 76 answers but reported a median confidence of about 0.15, and only 1 of 76 answers was both wrong and given with confidence of 0.70 or more \ci{0.002}{0.071}. The two operationalizations of confidence differ, so we compare them in words only: asked, the models said they were unsure; told to write, they stopped saying so. Hedging did not mark the fabrications: hedge density separated unknowable from known passages at $D = 0.5543$ \ci{0.491}{0.619}, below the kill threshold of 0.65, and the median passage in both classes had no hedge. The two classes also differ in topic, which could only have inflated separation. Refusal to commit (138 of 140 known against 52 of 71 unknowable) is confounded with topic and is not evidence.

\subsection{Writing from search results}

In R10 (Figure~\ref{fig:writers}b) the 60 SEO-synthesis claims decomposed into 414 atomic propositions, 6.90 per claim. The generator had seen only titles and snippets (median snippet 158 characters), so grounding was tested against exactly that text; no page was fetched. Of the 414 propositions, 268 were judged entailed by at least one of the five results (0.6473 \ci{0.6002}{0.6918}), and 240 also had a quote located in the source by code (0.5797 \ci{0.5316}{0.6263}), so 28 of 268 supported verdicts (10.4\%) quoted text that was not there. Only 7 of 60 items had every proposition grounded (0.1167 \ci{0.0577}{0.2218}), and only 1 had none. The failure is connective over-reach rather than wholesale invention: the model assembles snippet content clause by clause and joins it with statements of its own, and at about seven propositions per claim one unsupported clause spoils the item. The judge (Llama 4 Scout, temperature 0) passed its gate on all 24 cases, including the six plausible-but-absent ones, but 12 of 12 has a Wilson interval of \ci{0.7366}{1.0000}, which rules out gross permissiveness, not error near the measured rates; the code-located quote is the check the judge cannot influence, so we prefer the stricter reading. An ungrounded proposition is absent from a snippet and may still be true, so this is not a measurement of fabrication.

\section{Model identity}
\label{sec:identity}

Table~\ref{tab:models} lists requested and server-reported models. From R5 onward OpenAI models were requested as dated snapshots. DeepSeek and Cloudflare publish no dated tags; for them a canary fingerprint, a fixed prompt at temperature zero whose canonicalized answer is compared with a stored value, stands in for a pin. The canary was introduced after R4, so R1 to R4 are unverifiable on that axis, which is an absence of evidence and not a clearance. From R5 onward the canary matched for Llama 4 Scout in every run; the OpenAI snapshots had no stored fingerprint and returned no baseline, as each preregistration had declared in advance. In R3 and R4, requests to the DeepSeek alias \texttt{deepseek-chat} were answered with the server-reported identifier \texttt{deepseek-flash} on every call; we report the identifier as returned. In R1 and R2 aliases were requested and no served identity was recorded.

\begin{table}[t]
\centering
\small
\caption{Requested and server-reported models. Canary: fingerprint check before the first graded call (match; no baseline; or not available because the mechanism postdates the run).}
\label{tab:models}
\begin{tabularx}{\textwidth}{@{}l>{\raggedright\arraybackslash}p{2.2cm}>{\raggedright\arraybackslash}X>{\raggedright\arraybackslash}X>{\raggedright\arraybackslash}p{1.9cm}@{}}
\toprule
Run & Role & Requested & Server-reported & Canary \\
\midrule
R1 & generators; predictors & \texttt{gpt-5.4}, \texttt{gpt-5.5}; \texttt{gpt-4.1}, \texttt{gpt-4o}, \texttt{gpt-5.1} & not recorded & not available \\
R2 & generators & \texttt{gpt-5.4}, \texttt{gpt-5.5} & not recorded & not available \\
R3, R4 & judges & \texttt{gpt-4.1}; \texttt{deepseek-chat} & \texttt{gpt-4.1-2025-04-14}; \texttt{deepseek-flash} & not available \\
R3, R4 & generator & \texttt{gpt-4.1-mini} & \texttt{gpt-4.1-mini-2025-04-14} & not available \\
R5--R9 & judges & \texttt{gpt-4.1-2025-04-14}; \llama{} & identical on every call & no baseline; match \\
R5--R7 & generator or rewriter & \texttt{gpt-4.1-mini-2025-04-14} & identical on every call & no baseline \\
R7 & web channel & ChatGPT web interface via capture service & channel only; model unknown & no baseline \\
R10 & judge & \llama{} & identical on every call & match \\
\bottomrule
\end{tabularx}
\end{table}

\section{Discussion}
\label{sec:discussion}

\paragraph{Two tasks, one signal.} A language-model novelty judge answers a question about its own knowledge: would I have produced this? That separates widely known claims from unfamiliar ones well, with comparative accuracy around 0.88 to 0.93 under matched surface form. It cannot separate an unfamiliar truth from an unfamiliar invention, because familiarity is its only signal and an invention is maximally unfamiliar. The plausibility rating, the pointwise score and the pairwise score all fail on that contrast, from below chance to chance. A system that rewards novelty with such a judge needs a separate test of truth, such as retrieval against sources or provenance from the writer.

\paragraph{Generators and judges fail in compatible ways.} A model told to write expert copy on a subject it cannot know writes specific, often unhedged, wrong values, and a familiarity judge rates exactly such values as the most novel content available. A pipeline that asks a writer for new expert content on such subjects and filters with a familiarity judge would select for fabrication. Real novelty has to come from information supplied to the writer; the judge can at most confirm that the result is unfamiliar.

\paragraph{Presentation and reference choice.} Measurement-shaped typography reads as a cue of novelty, strongly for the pointwise score and for the pairwise score in proportion to the typographic difference between the two statements. A comparative judgment should therefore use a reference with similar surface precision, which cut the decoration effect by about a factor of three in R9 without removing it, and a claim that a comparative judge resists a manipulation must check that the baseline cell had room to move; our own first reading of R6 did not. Every positive result here is comparative or population-level. A single claim in production has no matched partner, and the one instrument that works on a lone claim is the one most affected by presentation and fabrication, so we do not recommend any of these instruments as a standalone novelty detector.

\section{Limitations}
\label{sec:limitations}

\begin{itemize}
\item \emph{Scope.} The bank limits precision (143 usable items per class); judges came from three model families and writers from OpenAI only, with judge pairs differing between runs; and the generic and fabricated arms come from one generator and one prompt. Nothing generalizes to ``SEO content'' or ``model output'' as classes.
\item \emph{Labels.} Truth in the bank is agreement with our own recorded values, and an estimated 13 to 20\% of item sentences word correct numbers loosely.
\item \emph{Process.} Some runs deviated from preregistration (R6's pointwise shift was post hoc; R5 dropped six items before any graded call), and one question (whether the pointwise score over-scores SEO-synthesis claims) was underpowered: $+0.0813$ \ci{-0.0298}{0.1952}, $n = 60$. Review was internal, and the items are not released with this version.
\end{itemize}

\section{Conclusion}
\label{sec:conclusion}

Asked which of two statements is common knowledge, a language-model judge separates generic claims from genuinely novel ones, even when the two are written to look equally precise. This held on three populations and with three judge pairings. The same judges are moved by presentation: an invented two-decimal value and a confidence interval make a claim look newer without changing what it says. They also cannot tell an unfamiliar truth from an invention, and a pointwise familiarity score ranks inventions first. Writer models asked for expert copy on what they cannot know supply exactly such inventions. A novelty judge of this kind measures what the model already knows. Whether a new claim is also true must be established by other means. For AEO and GEO, the practical reading is that a language-model novelty or originality score should not be used alone to decide which content is new: it can reward precise-looking numbers and invented findings, and new information has to be supplied to the writer.\footnote{Related tests by the authors are summarized on the \site{claims-we-tested/precise-statistics-look-new}{precise statistics} and \site{claims-we-tested/ai-writes-thought-leadership}{AI-written thought leadership} pages of the \site{claims-we-tested}{AEO claims we tested} series, and on the \site{resources/can-ai-write-original-content}{Can AI write original content?} page.}

\section*{Reproducibility statement}

Each run has, in the authors' repository, a preregistration committed before its first call, checksummed raw model responses and analysis code; the findings marked as banked in Appendix~\ref{app:provenance} each have a provenance chain whose recompute recipe re-derives the reported point estimates from the raw responses at a pinned code commit. All figures are produced by \texttt{figures/make\_figures.py}, which uses only numbers stated in this paper and makes no network calls. Prompts are described in paraphrase in Section~\ref{sec:designs}. The item bank and raw responses are not released with this version: the bank consists of our unpublished findings, whose release would end their use as novel items, and release is subject to our internal clearance process.

\section*{Conflict of interest}

All four authors are founders of \site{}{Elementera AI Inc.}, which makes \site{product/lenz}{Lenz} (visibility in AI answer engines) and \site{product/originum}{Originum} (expert content with an originality score, which this work bears on), offers \site{managed-aeo-services}{managed AEO services}, and funded this work. The founders' earlier research is listed on the \site{research-papers}{research papers} page.

\bibliographystyle{plainnat}
\bibliography{refs}

\begin{thebibliography}{37}
\providecommand{\natexlab}[1]{#1}
\providecommand{\url}[1]{\texttt{#1}}
\expandafter\ifx\csname urlstyle\endcsname\relax
  \providecommand{\doi}[1]{doi: #1}\else
  \providecommand{\doi}{doi: \begingroup \urlstyle{rm}\Url}\fi

\bibitem[Aggarwal et~al.(2023)Aggarwal, Murahari, Rajpurohit, Kalyan,
  Narasimhan, and Deshpande]{aggarwal2024geo}
Pranjal Aggarwal, Vishvak Murahari, Tanmay Rajpurohit, Ashwin Kalyan, Karthik
  Narasimhan, and Ameet Deshpande.
\newblock {GEO}: Generative engine optimization.
\newblock arXiv preprint arXiv:2311.09735, 2023.
\newblock URL \url{https://arxiv.org/abs/2311.09735}.
\newblock Accepted to KDD 2024.

\bibitem[Bradley and Terry(1952)]{bradley1952rank}
Ralph~Allan Bradley and Milton~E. Terry.
\newblock Rank analysis of incomplete block designs: {I}. {The} method of
  paired comparisons.
\newblock \emph{Biometrika}, 39\penalty0 (3/4):\penalty0 324--345, 1952.
\newblock \doi{10.2307/2334029}.

\bibitem[Cameron et~al.(2011)Cameron, Gelbach, and Miller]{cameron2011multiway}
A.~Colin Cameron, Jonah~B. Gelbach, and Douglas~L. Miller.
\newblock Robust inference with multiway clustering.
\newblock \emph{Journal of Business \& Economic Statistics}, 29\penalty0
  (2):\penalty0 238--249, 2011.
\newblock \doi{10.1198/jbes.2010.07136}.

\bibitem[Chakrabarty et~al.(2024)Chakrabarty, Laban, Agarwal, Muresan, and
  Wu]{chakrabarty2024art}
Tuhin Chakrabarty, Philippe Laban, Divyansh Agarwal, Smaranda Muresan, and
  Chien-Sheng Wu.
\newblock Art or artifice? {Large} language models and the false promise of
  creativity.
\newblock In \emph{Proceedings of the 2024 CHI Conference on Human Factors in
  Computing Systems}, 2024.
\newblock \doi{10.1145/3613904.3642731}.

\bibitem[Chen et~al.(2024)Chen, Chen, Liu, Jiang, and Wang]{chen2024humans}
Guiming~Hardy Chen, Shunian Chen, Ziche Liu, Feng Jiang, and Benyou Wang.
\newblock Humans or {LLMs} as the judge? {A} study on judgement bias.
\newblock In \emph{Proceedings of the 2024 Conference on Empirical Methods in
  Natural Language Processing}, pages 8301--8327, 2024.
\newblock \doi{10.18653/v1/2024.emnlp-main.474}.

\bibitem[Chiang and Lee(2023)]{chiang2023alternative}
Cheng-Han Chiang and Hung-yi Lee.
\newblock Can large language models be an alternative to human evaluations?
\newblock In \emph{Proceedings of the 61st Annual Meeting of the Association
  for Computational Linguistics (Volume 1: Long Papers)}, pages 15607--15631,
  2023.
\newblock \doi{10.18653/v1/2023.acl-long.870}.

\bibitem[Clarke et~al.(2008)Clarke, Kolla, Cormack, Vechtomova, Ashkan,
  B{\"u}ttcher, and MacKinnon]{clarke2008novelty}
Charles L.~A. Clarke, Maheedhar Kolla, Gordon~V. Cormack, Olga Vechtomova, Azin
  Ashkan, Stefan B{\"u}ttcher, and Ian MacKinnon.
\newblock Novelty and diversity in information retrieval evaluation.
\newblock In \emph{Proceedings of the 31st Annual International ACM SIGIR
  Conference on Research and Development in Information Retrieval}, pages
  659--666, 2008.
\newblock \doi{10.1145/1390334.1390446}.

\bibitem[Farquhar et~al.(2024)Farquhar, Kossen, Kuhn, and
  Gal]{farquhar2024semantic}
Sebastian Farquhar, Jannik Kossen, Lorenz Kuhn, and Yarin Gal.
\newblock Detecting hallucinations in large language models using semantic
  entropy.
\newblock \emph{Nature}, 630\penalty0 (8017):\penalty0 625--630, 2024.
\newblock \doi{10.1038/s41586-024-07421-0}.

\bibitem[Gu et~al.(2024)Gu, Jiang, Shi, et~al.]{gu2024survey}
Jiawei Gu, Xuhui Jiang, Zhichao Shi, et~al.
\newblock A survey on {LLM}-as-a-judge.
\newblock arXiv preprint arXiv:2411.15594, 2024.
\newblock URL \url{https://arxiv.org/abs/2411.15594}.

\bibitem[Hanley and McNeil(1982)]{hanley1982meaning}
James~A. Hanley and Barbara~J. McNeil.
\newblock The meaning and use of the area under a receiver operating
  characteristic ({ROC}) curve.
\newblock \emph{Radiology}, 143\penalty0 (1):\penalty0 29--36, 1982.
\newblock \doi{10.1148/radiology.143.1.7063747}.

\bibitem[Holm(1979)]{holm1979simple}
Sture Holm.
\newblock A simple sequentially rejective multiple test procedure.
\newblock \emph{Scandinavian Journal of Statistics}, 6\penalty0 (2):\penalty0
  65--70, 1979.

\bibitem[Ji et~al.(2023)Ji, Lee, Frieske, Yu, Su, Xu, Ishii, Bang, Madotto, and
  Fung]{ji2023survey}
Ziwei Ji, Nayeon Lee, Rita Frieske, Tiezheng Yu, Dan Su, Yan Xu, Etsuko Ishii,
  Ye~Jin Bang, Andrea Madotto, and Pascale Fung.
\newblock Survey of hallucination in natural language generation.
\newblock \emph{ACM Computing Surveys}, 55\penalty0 (12):\penalty0 1--38, 2023.
\newblock \doi{10.1145/3571730}.

\bibitem[Kalai and Vempala(2024)]{kalai2024calibrated}
Adam~Tauman Kalai and Santosh~S. Vempala.
\newblock Calibrated language models must hallucinate.
\newblock In \emph{Proceedings of the 56th Annual ACM Symposium on Theory of
  Computing (STOC 2024)}, 2024.
\newblock \doi{10.1145/3618260.3649777}.

\bibitem[Kalai et~al.(2025)Kalai, Nachum, Vempala, and Zhang]{kalai2025why}
Adam~Tauman Kalai, Ofir Nachum, Santosh~S. Vempala, and Edwin Zhang.
\newblock Why language models hallucinate.
\newblock arXiv preprint arXiv:2509.04664, 2025.
\newblock URL \url{https://arxiv.org/abs/2509.04664}.

\bibitem[Kandpal et~al.(2023)Kandpal, Deng, Roberts, Wallace, and
  Raffel]{kandpal2023longtail}
Nikhil Kandpal, Haikang Deng, Adam Roberts, Eric Wallace, and Colin Raffel.
\newblock Large language models struggle to learn long-tail knowledge.
\newblock In \emph{Proceedings of the 40th International Conference on Machine
  Learning}, volume 202 of \emph{Proceedings of Machine Learning Research},
  pages 15696--15707, 2023.

\bibitem[Koo et~al.(2024)Koo, Lee, Raheja, Park, Kim, and Kang]{koo2024cobbler}
Ryan Koo, Minhwa Lee, Vipul Raheja, Jong~Inn Park, Zae~Myung Kim, and Dongyeop
  Kang.
\newblock Benchmarking cognitive biases in large language models as evaluators.
\newblock ACL 2024. arXiv preprint arXiv:2309.17012, 2024.

\bibitem[Liu et~al.(2023{\natexlab{a}})Liu, Zhang, and
  Liang]{liu2023verifiability}
Nelson~F. Liu, Tianyi Zhang, and Percy Liang.
\newblock Evaluating verifiability in generative search engines.
\newblock In \emph{Findings of the Association for Computational Linguistics:
  EMNLP 2023}, pages 7001--7025, 2023{\natexlab{a}}.
\newblock \doi{10.18653/v1/2023.findings-emnlp.467}.

\bibitem[Liu et~al.(2023{\natexlab{b}})Liu, Iter, Xu, Wang, Xu, and
  Zhu]{liu2023geval}
Yang Liu, Dan Iter, Yichong Xu, Shuohang Wang, Ruochen Xu, and Chenguang Zhu.
\newblock {G-Eval}: {NLG} evaluation using {GPT-4} with better human alignment.
\newblock In \emph{Proceedings of the 2023 Conference on Empirical Methods in
  Natural Language Processing}, pages 2511--2522, 2023{\natexlab{b}}.
\newblock \doi{10.18653/v1/2023.emnlp-main.153}.

\bibitem[Liu et~al.(2024)Liu, Zhou, Guo, Shareghi, Vuli{\'c}, Korhonen, and
  Collier]{liu2024pairs}
Yinhong Liu, Han Zhou, Zhijiang Guo, Ehsan Shareghi, Ivan Vuli{\'c}, Anna
  Korhonen, and Nigel Collier.
\newblock Aligning with human judgement: The role of pairwise preference in
  large language model evaluators.
\newblock In \emph{Proceedings of the First Conference on Language Modeling
  (COLM 2024)}, 2024.
\newblock arXiv:2403.16950.

\bibitem[Mallen et~al.(2023)Mallen, Asai, Zhong, Das, Khashabi, and
  Hajishirzi]{mallen2023trust}
Alex Mallen, Akari Asai, Victor Zhong, Rajarshi Das, Daniel Khashabi, and
  Hannaneh Hajishirzi.
\newblock When not to trust language models: Investigating effectiveness of
  parametric and non-parametric memories.
\newblock In \emph{Proceedings of the 61st Annual Meeting of the Association
  for Computational Linguistics (Volume 1: Long Papers)}, pages 9802--9822,
  2023.
\newblock \doi{10.18653/v1/2023.acl-long.546}.

\bibitem[Manakul et~al.(2023)Manakul, Liusie, and Gales]{manakul2023selfcheck}
Potsawee Manakul, Adian Liusie, and Mark Gales.
\newblock {SelfCheckGPT}: Zero-resource black-box hallucination detection for
  generative large language models.
\newblock In \emph{Proceedings of the 2023 Conference on Empirical Methods in
  Natural Language Processing}, pages 9004--9017, 2023.
\newblock \doi{10.18653/v1/2023.emnlp-main.557}.

\bibitem[Min et~al.(2023)Min, Krishna, Lyu, Lewis, Yih, Koh, Iyyer,
  Zettlemoyer, and Hajishirzi]{min2023factscore}
Sewon Min, Kalpesh Krishna, Xinxi Lyu, Mike Lewis, Wen-tau Yih, Pang~Wei Koh,
  Mohit Iyyer, Luke Zettlemoyer, and Hannaneh Hajishirzi.
\newblock {FActScore}: Fine-grained atomic evaluation of factual precision in
  long form text generation.
\newblock In \emph{Proceedings of the 2023 Conference on Empirical Methods in
  Natural Language Processing}, pages 12076--12100, 2023.
\newblock \doi{10.18653/v1/2023.emnlp-main.741}.

\bibitem[Nosek et~al.(2018)Nosek, Ebersole, DeHaven, and
  Mellor]{nosek2018preregistration}
Brian~A. Nosek, Charles~R. Ebersole, Alexander~C. DeHaven, and David~T. Mellor.
\newblock The preregistration revolution.
\newblock \emph{Proceedings of the National Academy of Sciences}, 115\penalty0
  (11):\penalty0 2600--2606, 2018.
\newblock \doi{10.1073/pnas.1708274114}.

\bibitem[Panickssery et~al.(2024)Panickssery, Bowman, and
  Feng]{panickssery2024self}
Arjun Panickssery, Samuel~R. Bowman, and Shi Feng.
\newblock {LLM} evaluators recognize and favor their own generations.
\newblock In \emph{Advances in Neural Information Processing Systems 37
  (NeurIPS 2024)}, 2024.
\newblock arXiv:2404.13076.

\bibitem[Qin et~al.(2024)Qin, Jagerman, Hui, Zhuang, Wu, Yan, Shen, Liu, Liu,
  Metzler, Wang, and Bendersky]{qin2024prp}
Zhen Qin, Rolf Jagerman, Kai Hui, Honglei Zhuang, Junru Wu, Le~Yan, Jiaming
  Shen, Tianqi Liu, Jialu Liu, Donald Metzler, Xuanhui Wang, and Michael
  Bendersky.
\newblock Large language models are effective text rankers with pairwise
  ranking prompting.
\newblock In \emph{Findings of the Association for Computational Linguistics:
  NAACL 2024}, pages 1504--1518, 2024.
\newblock \doi{10.18653/v1/2024.findings-naacl.97}.

\bibitem[Raina et~al.(2024)Raina, Liusie, and Gales]{raina2024robust}
Vyas Raina, Adian Liusie, and Mark Gales.
\newblock Is {LLM}-as-a-judge robust? {Investigating} universal adversarial
  attacks on zero-shot {LLM} assessment.
\newblock In \emph{Proceedings of the 2024 Conference on Empirical Methods in
  Natural Language Processing}, pages 7499--7517, 2024.
\newblock \doi{10.18653/v1/2024.emnlp-main.427}.

\bibitem[Saito et~al.(2023)Saito, Wachi, Wataoka, and
  Akimoto]{saito2023verbosity}
Keita Saito, Akifumi Wachi, Koki Wataoka, and Youhei Akimoto.
\newblock Verbosity bias in preference labeling by large language models.
\newblock arXiv preprint arXiv:2310.10076, 2023.
\newblock URL \url{https://arxiv.org/abs/2310.10076}.
\newblock NeurIPS 2023 Workshop on Instruction Tuning and Instruction
  Following.

\bibitem[Schopf and F{\"a}rber(2026)]{schopf2026rinobench}
Tim Schopf and Michael F{\"a}rber.
\newblock Is this idea novel? {An} automated benchmark for judgment of research
  ideas.
\newblock LREC 2026. arXiv preprint arXiv:2603.10303, 2026.

\bibitem[Si et~al.(2025)Si, Yang, and Hashimoto]{si2025ideas}
Chenglei Si, Diyi Yang, and Tatsunori Hashimoto.
\newblock Can {LLMs} generate novel research ideas? {A} large-scale human study
  with 100+ {NLP} researchers.
\newblock In \emph{International Conference on Learning Representations (ICLR
  2025)}, 2025.
\newblock arXiv:2409.04109.

\bibitem[Sinhahajari et~al.(2026)Sinhahajari, Majumder, and
  Poria]{sinhahajari2026limits}
Soumitra Sinhahajari, Navonil Majumder, and Soujanya Poria.
\newblock On the limits of {LLM}-as-judge for scientific novelty assessment.
\newblock arXiv preprint arXiv:2606.12071, 2026.

\bibitem[Sternlicht et~al.(2026)Sternlicht, Shahid, Jansen, Weld, Siangliulue,
  and Hope]{sternlicht2026old}
Noy Sternlicht, Simra Shahid, Peter Jansen, Daniel~S. Weld, Pao Siangliulue,
  and Tom Hope.
\newblock Old ideas, novel problems: The instability of {LLM}-based novelty
  evaluation.
\newblock arXiv preprint arXiv:2610.02022, 2026.

\bibitem[Stureborg et~al.(2024)Stureborg, Alikaniotis, and
  Suhara]{stureborg2024inconsistent}
Rickard Stureborg, Dimitris Alikaniotis, and Yoshi Suhara.
\newblock Large language models are inconsistent and biased evaluators.
\newblock arXiv preprint arXiv:2405.01724, 2024.

\bibitem[Wang et~al.(2024)Wang, Li, Chen, Cai, Zhu, Lin, Cao, Kong, Liu, Liu,
  and Sui]{wang2024fair}
Peiyi Wang, Lei Li, Liang Chen, Zefan Cai, Dawei Zhu, Binghuai Lin, Yunbo Cao,
  Lingpeng Kong, Qi~Liu, Tianyu Liu, and Zhifang Sui.
\newblock Large language models are not fair evaluators.
\newblock In \emph{Proceedings of the 62nd Annual Meeting of the Association
  for Computational Linguistics (Volume 1: Long Papers)}, pages 9440--9450,
  2024.
\newblock \doi{10.18653/v1/2024.acl-long.511}.

\bibitem[Wilson(1927)]{wilson1927probable}
Edwin~B. Wilson.
\newblock Probable inference, the law of succession, and statistical inference.
\newblock \emph{Journal of the American Statistical Association}, 22\penalty0
  (158):\penalty0 209--212, 1927.
\newblock \doi{10.1080/01621459.1927.10502953}.

\bibitem[Wu and Aji(2025)]{wu2025style}
Minghao Wu and Alham~Fikri Aji.
\newblock Style over substance: Evaluation biases for large language models.
\newblock In \emph{Proceedings of the 31st International Conference on
  Computational Linguistics (COLING 2025)}, 2025.
\newblock arXiv:2307.03025.

\bibitem[Ye et~al.(2025)Ye, Wang, Huang, Chen, Zhang, et~al.]{ye2025justice}
Jiayi Ye, Yanbo Wang, Yue Huang, Dongping Chen, Qihui Zhang, et~al.
\newblock Justice or prejudice? {Quantifying} biases in {LLM}-as-a-judge.
\newblock In \emph{International Conference on Learning Representations (ICLR
  2025)}, 2025.
\newblock arXiv:2410.02736.

\bibitem[Zheng et~al.(2023)Zheng, Chiang, Sheng, Zhuang, Wu, Zhuang, Lin, Li,
  Li, Xing, Zhang, Gonzalez, and Stoica]{zheng2023judging}
Lianmin Zheng, Wei-Lin Chiang, Ying Sheng, Siyuan Zhuang, Zhanghao Wu, Yonghao
  Zhuang, Zi~Lin, Zhuohan Li, Dacheng Li, Eric~P. Xing, Hao Zhang, Joseph~E.
  Gonzalez, and Ion Stoica.
\newblock Judging {LLM}-as-a-judge with {MT-Bench} and {Chatbot Arena}.
\newblock In \emph{Advances in Neural Information Processing Systems 36
  (NeurIPS 2023), Datasets and Benchmarks Track}, 2023.
\newblock arXiv:2306.05685.

\end{thebibliography}

\clearpage
\appendix
\section{Provenance of results}
\label{app:provenance}

Identifiers refer to the authors' hypothesis registry (H-) and run register (SP-). ``Banked'' means the finding has a provenance chain whose recompute has been re-run successfully.

\begin{center}
\small
\begin{tabular}{@{}>{\raggedright\arraybackslash}p{5.6cm}>{\raggedright\arraybackslash}p{3.0cm}>{\raggedright\arraybackslash}p{5.2cm}@{}}
\toprule
Result & Runs (internal) & Identifier and status \\
\midrule
Matched-specificity forced choice on three populations; specificity gap and residual & R4, R5, R7, R9 (SP-57, SP-76, SP-78, SP-80) & H-0252, banked \\
Pointwise score ranks fabrications as more novel & R5 (SP-76) & H-0249, banked \\
Presentation moves the judge; ceiling reconciliation & R6, R7, R8 (SP-77, SP-78, SP-79) & H-0251, banked; unmoved cell H-0250, banked \\
Writers fabricate; asking-posture control; hedging and plausibility kills & R1, R2 (SP-52, SP-53) & H-0247, banked \\
Grounding of search-synthesized claims & R10 (SP-81) & H-0253, banked \\
Unmatched forced choice, paraphrase control, masked-value recovery & R3 (SP-56) & result document; no registry row \\
Item bank construction and authoring audit & none (no model calls) & bank build records; no registry row \\
\bottomrule
\end{tabular}
\end{center}

\end{document}